\pdfoutput=1
\documentclass{article}
\PassOptionsToPackage{numbers,sort&compress}{natbib}
\usepackage[preprint]{neurips_2025}
\usepackage[utf8]{inputenc}
\usepackage[T1]{fontenc}
\usepackage[hypertexnames=false]{hyperref}
\usepackage{url}
\usepackage{booktabs}
\usepackage{amsfonts,amsmath,amssymb}
\usepackage{nicefrac}
\usepackage{microtype}
\usepackage{xcolor}
\usepackage{colortbl}
\definecolor{astrarow}{HTML}{DCE6F2}
\usepackage{graphicx}
\usepackage{multirow}
\usepackage{tikz}
\usepackage{algorithm}
\usepackage{algpseudocode}
\usetikzlibrary{arrows.meta,positioning}

\newcommand{\Q}{\boldsymbol{Q}}
\newcommand{\K}{\boldsymbol{K}}
\newcommand{\V}{\boldsymbol{V}}
\newcommand{\qb}{\bar{\boldsymbol{q}}}
\newcommand{\kb}{\bar{\boldsymbol{k}}}
\newcommand{\vb}{\bar{\boldsymbol{v}}}

\title{Astra-Attn: Adaptive Sparsity Through Routing and Allocation for Video Diffusion Transformers}

\author{%
  Wenqi Zeng$^{1}$ \qquad Haotian Ma$^{2}$ \qquad YuAng Chen$^{3}$ \\
  $^{1}$The Hong Kong University of Science and Technology \\
  $^{2}$The Chinese University of Hong Kong, Shenzhen \\
  $^{3}$The Chinese University of Hong Kong
}
\hypersetup{pdftitle={Astra-Attn: Adaptive Sparsity Through Routing and Allocation for Video Diffusion Transformers},
  pdfauthor={Wenqi Zeng, Haotian Ma, YuAng Chen}}

\begin{document}
\maketitle

\begin{abstract}
Sparse attention accelerates video diffusion by computing selected blocks exactly and approximating the rest.
The same fraction of exact blocks can produce very different errors across heads and across generation requests.
We introduce \textbf{Astra-Attn} (Adaptive Sparsity Through Routing and Allocation), a training-free method that uses
the final dense warm-up step to estimate how each head's projected error changes with its allocation of exact
blocks. Astra-Attn allocates a budget using these measurements and ranks blocks within each query row by pooled
attention mass and key variation along the query direction. The allocation is fitted on the current request
without an offline head table. At matched reference sparsities near 85\,\%, Astra-Attn improves PSNR to the dense
output by 0.30--2.48\,dB over Sol-Attn across Wan2.1-14B, HunyuanVideo-13B and LTX-2.3-22B. It also yields
the lowest LPIPS among the evaluated methods at these operating points. The fidelity gain also allows
Astra-Attn to use higher sparsity at selected operating points, reducing generation latency while remaining
closer to the dense reference than Sol-Attn. Code is available at \url{https://github.com/yuang-chen/Astra-Attn}.
\end{abstract}

\begin{figure}[!ht]
\centering
\vspace{-4pt}
\includegraphics[width=0.94\linewidth]{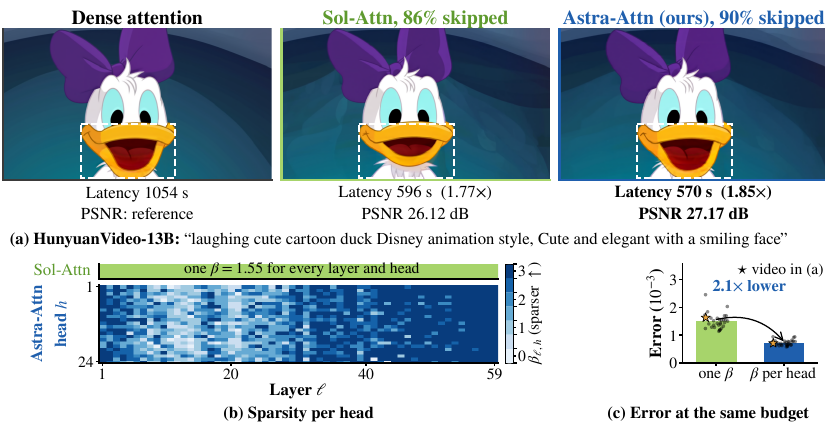}
\vspace{-2pt}
\caption{\textbf{Astra-Attn adapts sparsity to each head and request.} (a)~One HunyuanVideo-13B clip generated with
dense attention, Sol-Attn at 86\,\% reference sparsity and Astra-Attn at 90\,\%. Latency and PSNR are for this clip.
The box marks the mouth. (b)~Threshold coefficients $\beta$ for the same clip. Larger values tend to keep
fewer blocks. (c)~Predicted per-head attention error at the same reference budget, with shared or per-head
thresholds. Each dot represents a video.}

\label{fig:teaser}
\end{figure}

\section{Introduction}

Video diffusion transformers repeatedly apply self-attention to sequences of space-time
tokens~\cite{dit,wan,hunyuan}. As clip duration or resolution increases, the number of token pairs
grows quadratically with sequence length~\cite{vaswani}. In our setup, dense HunyuanVideo-13B takes
about 18 minutes on one GPU to generate a five-second 720p clip. Sparse attention aims to reduce
this cost while preserving the output of the pretrained model.

Sparse methods select blocks of tokens using fixed patterns~\cite{svg1,sta,radial}, current
activations~\cite{svg2,sparge,xattn}, or patterns learned during training~\cite{vsa,sla}.
Exact-or-approximate methods~\cite{pisa,svgear} evaluate selected blocks exactly and use summaries
for the rest. Even a block that receives substantial attention may be well represented by its
summary. Evaluating that block exactly would then do little to bring the output closer to dense
attention. \emph{Given a fixed budget of exact block evaluations, how should they be distributed
across heads and blocks to preserve fidelity?}

For one HunyuanVideo-13B request at a single denoising step, redistributing exact evaluations across
heads reduced their total projected error by about 60\,\% relative to a shared threshold at the same
budget (Figure~\ref{fig:observe}a). Projected error measures how far a head's contribution to the
layer output deviates from its dense counterpart after the output projection. The allocation also
varied with the input. Across pairs of prompts compared at the same step, 27\,\% of heads on average
received a different threshold (Figure~\ref{fig:observe}b). These observations motivate measuring the
benefit of exact computation on the request being generated.

We introduce \textbf{Astra-Attn}, a training-free sparse attention method. During the final dense warm-up
step, Astra-Attn estimates how much each head's error falls as it receives more exact blocks. It uses
these measurements to allocate the request's budget across heads. Within each head, it selects
blocks for each query using both their estimated attention and the variation in their keys along
the query direction. This gives priority to blocks that carry weight and whose summaries may
misrepresent their contribution (Figure~\ref{fig:compare}).

We make three contributions:
\begingroup
\setlength{\leftmargini}{1em}
\begin{itemize}
\item \textbf{Head allocations vary across requests.} Transferring an allocation fitted on one
  prompt to another increases projected error on average. Fitting on the current request achieves
  accuracy comparable to a table calibrated on eight prompts in our HunyuanVideo ablation,
  without a separate calibration run (\S\ref{sec:heads}, \S\ref{sec:ablation}).
\item \textbf{Error-guided allocation and block selection.} We formulate allocation across heads
  as minimising measured approximation error under a shared budget. With the resulting block counts
  held fixed, our query-dependent ranking reduces relative attention-output error by a further
  6--10\,\% in the routing ablation (\S\ref{sec:ablation}).
\item \textbf{A better fidelity--latency trade-off.} At matched reference sparsity, Astra-Attn lowers
  LPIPS relative to Sol-Attn on all three models. On HunyuanVideo-13B, raising Astra-Attn's sparsity to
  91\,\% brings generation time to 562 seconds per video, compared with 586 seconds for Sol-Attn
  at 86\,\% sparsity, with similar PSNR against dense generation (\S\ref{sec:main}).
\end{itemize}
\endgroup

\section{Preliminaries}\label{sec:background}

\begin{figure}[t]
\centering
\includegraphics[width=\linewidth]{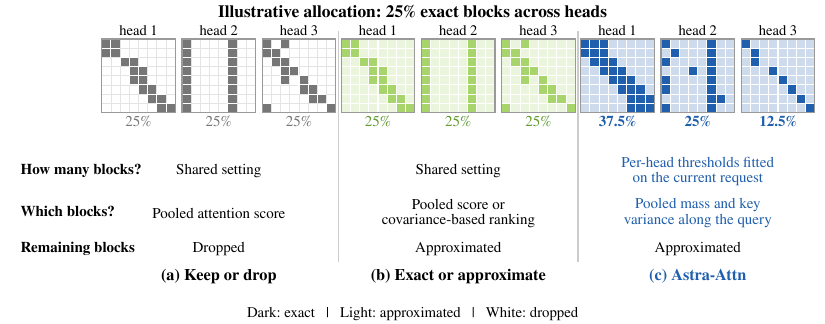}
\caption{\textbf{Allocation and routing in block-sparse attention.} Each grid shows one head, with query
blocks as rows and key blocks as columns. The schematic uses 25\,\% exact blocks across heads in each panel.
(a)~Keep or drop (e.g., SVG2 and XAttention). (b)~Exact or approximate (e.g., PISA and Sol-Attn).
(c)~Astra-Attn fits a threshold per head on the current request and ranks blocks using pooled mass and
key variance along the query.}
\label{fig:compare}
\end{figure}

\paragraph{Attention in video DiTs.}
A video diffusion transformer denoises a sequence of $L$ tokens over $T$ steps. In the self-attention
layers studied here, a dense head with $\Q,\K,\V\in\mathbb{R}^{L\times d}$ computes
$\boldsymbol{O}=\operatorname{softmax}(\Q\K^{\top}/\sqrt d)\V$ at a cost of $O(L^2d)$ per step.
Following prior work, we begin with a dense warm-up~\cite{sol,pisa,svg2}. The last warm-up step,
$t_w$, supplies the dense outputs against which Astra-Attn evaluates candidate approximations for the
current request.

\paragraph{Exact-or-approximate block-sparse attention.}
We divide the sequence into $N=\lceil L/B\rceil$ blocks of up to $B=64$ tokens. A binary mask
$M\in\{0,1\}^{N\times N}$ marks exact pairs of query and key blocks. For a query token $x$ in
block $i$, a selected key block contributes its individual keys and values. An unselected block
$j$ contributes a summary consisting of its mean key $\kb_j$ and mean value $\vb_j$, weighted by
its token count $n_j$. Both contributions enter the same softmax. With this zeroth-order
approximation~\cite{sol}, the output for token $x$ is
\begin{equation}
\boldsymbol{o}_x=\frac{\sum_{j:M_{ij}=1}\sum_{t\in j}e^{a_{xt}}\boldsymbol{v}_t
  +\sum_{j:M_{ij}=0}n_j\,e^{\hat a_{xj}}\,\vb_j}
 {\sum_{j:M_{ij}=1}\sum_{t\in j}e^{a_{xt}}+\sum_{j:M_{ij}=0}n_j\,e^{\hat a_{xj}}},\qquad
a_{xt}=\frac{\boldsymbol{q}_x\boldsymbol{k}_t^{\top}}{\sqrt d},\quad
\hat a_{xj}=\frac{\boldsymbol{q}_x\kb_j^{\top}}{\sqrt d}.\label{eq:sparse}
\end{equation}
The summary score $\hat a_{xj}$ uses the individual query $\boldsymbol{q}_x$, so tokens in
the same query block can assign different weights to the same summary. Block selection uses the
pooled score $s_{ij}=\qb_i\kb_j^{\top}/\sqrt d$, where $\qb_i$ is the mean query in block $i$.
A block can carry substantial attention mass and still introduce little error if its summary
accurately represents its contribution.

\paragraph{Selection rules.}
For query row $i$, selection determines \emph{how many} key blocks are exact,
$K_i=\sum_j M_{ij}$, and \emph{which} blocks fill those slots (Figure~\ref{fig:compare}).
The request's budget is the mean fraction of exact block pairs across heads and layers at the
final warm-up step. Selection rules can use a fixed count per row, a cumulative-mass
target~\cite{svg2,pisa}, or a threshold on pooled scores. Sol-Attn~\cite{sol} uses
\begin{equation}
\tau_i=\mu_i+\beta\,\sigma_i,\qquad M_{ij}=1\ \text{if}\ s_{ij}>\tau_i\ \text{or}\ j\in\mathcal{M}_i .\label{eq:sol}
\end{equation}
Here $\mu_i$ is the row mean and $\sigma_i$ estimates the row standard deviation from the diagonal covariance
of the pooled keys. Both can be computed without materialising the score map. Sol-Attn shares $\beta$ across
heads and layers. The mandatory set $\mathcal{M}_i$ includes neighbouring blocks ($|i-j|\le1$) and, on
HunyuanVideo, text key blocks.

The coefficient $\beta$ sets the cutoff in units of estimated row standard deviation above the
mean. For Gaussian scores with exact row statistics, the fraction exceeding the cutoff is
$1-\Phi(\beta)$, where $\Phi$ is the standard normal cumulative distribution function. This
fraction falls from 50\,\% at $\beta=0$ to 2.3\,\% at $\beta=2$. We measure $K_i$ directly
because the score distribution varies by row and mandatory blocks also count.

Astra-Attn fits one coefficient $\beta_{\ell,h}$ per head and layer on the current request. At each
subsequent sparse attention call, applying that coefficient to row $i$ determines $K_i$.
Astra-Attn keeps the mandatory blocks and fills the remaining slots using a query-dependent estimate
of block-summary error (Figure~\ref{fig:compare}c).

\section{Method}\label{sec:method}

During the final dense warm-up step, Astra-Attn measures how each head's error changes with its exact-block
fraction and fits one threshold coefficient per head (\S\ref{sec:heads}). At each subsequent sparse
attention call, that coefficient determines how many blocks each query row evaluates exactly.
A query-dependent score determines which blocks fill those slots (\S\ref{sec:route}).
Algorithm~\ref{alg:astra} summarises the procedure.

\subsection{Problem formulation}\label{sec:formulation}

Let $e_{\ell,h}(M)$ be the error of head $h$ in layer $\ell$ under a selection $M$ (\S\ref{sec:background}) and
$c_{\ell,h}(M)$ its cost, the fraction of block pairs that $M$ computes exactly.  For the request being generated,
Astra-Attn seeks the selections that minimise the total error under a budget on the mean cost,
\begin{equation}
\min_{\{M_{\ell,h}\}}\ \sum_{\ell,h}e_{\ell,h}(M_{\ell,h})\quad\text{s.t.}\quad
\operatorname{mean}_{\ell,h}\,c_{\ell,h}(M_{\ell,h})\le\rho^{\star}.\label{eq:problem}
\end{equation}
Here $e_{\ell,h}$ measures the discrepancy from the dense head output after projection into the
residual stream. Summing these errors gives a proxy for layer error that omits interactions between heads.
At the last dense warm-up step, Astra-Attn measures the mean exact fraction under a shared reference
coefficient $\beta_0$ in the model's token order and sets
$\rho^\star=\operatorname{mean}_{\ell,h}c_{\ell,h}(\beta_0)$. Reference sparsity is $1-\rho^\star$.

Astra-Attn approximates Eq.~\eqref{eq:problem} by fitting each head's coefficient $\beta_{\ell,h}$ to
measured costs and errors under this common budget. Later steps reuse the coefficients on new
activations, so row counts and the realised exact fraction can change. Routing preserves each
row's resulting count while choosing which blocks receive exact computation.

\subsection{Request-aware allocation}\label{sec:heads}

\begin{figure}[t]
\centering
\includegraphics[width=\linewidth]{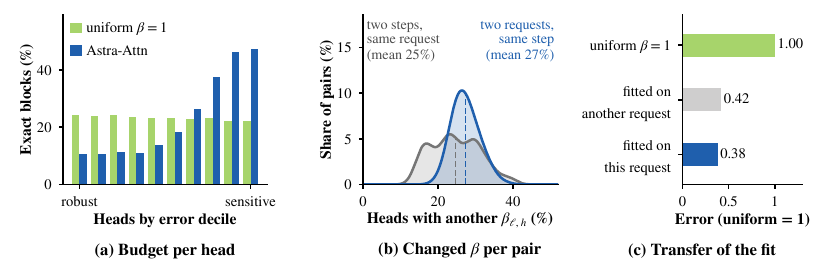}
\caption{\textbf{Head allocations vary across requests.} HunyuanVideo-13B, 16 prompts and three steps in $4{\times}4{\times}4$ cube order.
(a)~Exact-block fractions by head error decile for one request and step. Deciles are defined under $\beta=1$.
(b)~Fraction of heads whose coefficient changes across prompts at the same step or across steps for the same
prompt. Dashed lines mark the means. (c)~Projected error relative to the shared threshold when fitting on the
same or a different request.}
\label{fig:observe}
\end{figure}

\paragraph{Measuring at the final dense warm-up step.}
At step $t_w$, Astra-Attn counts exact pairs across \emph{all} query blocks to obtain each candidate's
cost and evaluates sparse outputs on 32 sampled query blocks to estimate its error. The dense
forward at this step supplies the reference output for every sparse-eligible layer.
The candidate coefficients form the grid
\begin{equation}
\mathcal{G}=\{0.5\,k : k=0,1,\dots,K\},\qquad K=\max\bigl(4,\ \lceil 2(\beta_0+1)\rceil\bigr),\label{eq:grid}
\end{equation}
which samples the cutoff of Eq.~\eqref{eq:sol} every half standard deviation and reaches at least one above the
budget coefficient $\beta_0$, so that a head can be made sparser than the budget.  Under the Gaussian reference model of \S\ref{sec:background},
the expected fractions above $\beta=0,1,2,3$ are approximately 50\,\%, 16\,\%, 2.3\,\%, and 0.1\,\%, respectively.
To measure the cost at each cutoff, Astra-Attn counts all block
pairs that exceed the threshold or are mandatory. If $\beta_0$ falls outside the candidate grid, we measure its cost separately to set
$\rho^\star$. On the sampled rows, we apply the head's slice of the output projection to the
difference between sparse and dense head outputs. Dividing its squared norm by the squared norm
of the projected dense layer output gives $e_{\ell,h}(\beta)$. With classifier-free guidance,
we average costs and errors across both passes before fitting the coefficients.

\paragraph{Greedy allocation.}
Starting from each head's cheapest point on the lower convex hull of its cost--error curve, we consider the
available upgrades in order of error reduction per unit of added cost. We accept an upgrade only if it fits
within $\rho^{\star}$. Discrete choices can leave some of the budget unused. This greedy procedure approximates
Eq.~\eqref{eq:problem} and takes about 20\,ms for the 1{,}416 sparse heads of HunyuanVideo-13B. We use the
resulting $\beta_{\ell,h}$ for the remaining steps and discard them after the request.

\paragraph{Why fit each request?}
For the HunyuanVideo request and step in Figure~\ref{fig:observe}a, reallocating exact blocks at
the same budget reduces total projected head error by a factor of 2.5. At a fixed step, 27\,\%
of coefficients change on average across prompt pairs (range 19--38\,\%). Across steps of the
same prompt, 25\,\% change on average (Figure~\ref{fig:observe}b). Applying another prompt's
allocation gives higher projected error on average than fitting the current prompt
(Figure~\ref{fig:observe}c). Fitting once per request limits calibration to a single step.

\subsection{Query-aware routing}\label{sec:route}

Once the threshold sets $K_i$, routing chooses which blocks to evaluate exactly. Consider a
key block whose keys all have the same projection onto a query. Every token in the block then
receives the same attention score, and the block's mean value reproduces its exact contribution,
even if the block carries substantial attention mass.

\paragraph{Error of a block summary.}
For query token $x$ and key block $j$, write $a_{xt}=\hat a_{xj}+\delta_{xt}$, where
$\delta_{xt}=\boldsymbol{q}_x(\boldsymbol{k}_t-\kb_j)^{\top}/\sqrt d$ has zero mean over the block.
In Eq.~\eqref{eq:sparse}, the block's exact denominator contribution is
$n_j e^{\hat a_{xj}}\operatorname{mean}_{t\in j}e^{\delta_{xt}}$. The summary uses
$n_j e^{\hat a_{xj}}$. For small deviations, the linear term averages to zero, leaving
$\tfrac12\operatorname{Var}_{t\in j}(\delta_{xt})$ as the leading correction to the multiplier.
The numerator also depends on how $e^{\delta_{xt}}$ varies with the token values.
We therefore use projected score variance as a routing signal. Its exact value for query $x$ is
$\boldsymbol{q}_x\Sigma_j\boldsymbol{q}_x^{\top}/d$, where $\Sigma_j$ is the key covariance.
Using the block mean query and the diagonal of $\Sigma_j$ gives a score computable for each block pair:

\begin{equation}
r_{ij}=s_{ij}+\log n_j+\lambda\log\bigl(\varepsilon+u_{ij}\bigr),\qquad
u_{ij}=\frac{1}{d}\sum_{c=1}^{d}\qb_{i,c}^{\,2}\operatorname{Var}_c(\K_j).\label{eq:route}
\end{equation}
The first two terms are the logarithm of the block's proxy mass $n_je^{s_{ij}}$, the third the logarithm of its
score variation along the pooled query. Each row keeps the mandatory blocks first, then fills the remaining
slots with the highest-scoring candidates. The projected variation is query dependent, whereas PISA's key
covariance prior is shared across queries~\cite{pisa}. We selected $\lambda=2$ and $\varepsilon=10^{-3}$ on four
development prompts and held them fixed across models.

\begin{algorithm}[t]
\caption{Astra-Attn for one request, with routing shown for one layer.}
\label{alg:astra}
\small
\begin{algorithmic}[1]
\Require budget coefficient $\beta_0$, grid $\mathcal{G}$, warm-up length $t_w$, routing weight $\lambda$
\For{$t=1,\ldots,t_w-1$} \State dense attention \EndFor
\State At step $t_w$, compute dense reference outputs.
\State For $\beta\in\mathcal G\cup\{\beta_0\}$, count exact pairs over all rows for $c_{\ell,h}(\beta)$.
\State For $\beta\in\mathcal G$, estimate $e_{\ell,h}(\beta)$ on 32 sampled query blocks.

\State $\rho^{\star}\gets\operatorname{mean}_{\ell,h}c_{\ell,h}(\beta_0)$;\quad
  $\{\beta_{\ell,h}\}\gets$ greedy on the lower convex hulls of $(c_{\ell,h},e_{\ell,h})$ up to $\rho^{\star}$
\For{$t=t_w+1,\ldots,T$}
  \State block statistics $\qb_i,\kb_j,\operatorname{Var}(\K_j),\mu_i,\sigma_i$ in one fused pass
  \State $K_i\gets\bigl|\{j:s_{ij}>\mu_i+\beta_{\ell,h}\sigma_i\}\cup\mathcal{M}_i\bigr|$
  \State Keep $\mathcal{M}_i$ and fill the remaining slots by $r_{ij}$ \Comment{Eq.~\eqref{eq:route}}
  \State exact blocks plus summaries with the one-byte mask $M$ \Comment{Eq.~\eqref{eq:sparse}}
\EndFor
\end{algorithmic}
\end{algorithm}

\subsection{Efficient implementation}\label{sec:cost}

Astra-Attn measures head errors once per request and constructs a selection mask at each sparse
attention call. These operations have different costs: measurement compares candidate thresholds
with a dense reference, while routing writes a mask with $H N^2$ entries for $H$ heads
(83 million entries on HunyuanVideo).

\paragraph{Once per request.}
We count exact pairs under each candidate threshold across every row. For the separate error
measurement, we give unsampled rows an infinite threshold, so they retain only mandatory blocks
and summaries. Each row's softmax depends only on its own selection, leaving the sampled outputs
unchanged. To compute projected error, we cache the Gram matrix $W_h^{\top}W_h$ of each head's
output projection and evaluate the corresponding quadratic form on its output difference.
Costs and errors stay on the GPU until a single transfer per request. Against full-row evaluation,
this procedure gives identical costs, errors agreeing to $3\times10^{-6}$, and the same fitted
coefficients. On Wan2.1-14B, sampled measurement reduces calibration time from 35--43\,s to 8.2\,s per video.

\paragraph{At each sparse attention call.}
A fused pass computes block means, per-dimension key variances, and row statistics. Two batched
matrix products give the pooled scores $s_{ij}$ and projected spreads $u_{ij}$. A selection
kernel computes each row's count, forms the routing scores, and finds the cutoff by 32-step
radix selection, which reproduced sort-based selection in our checks.

The kernel writes one signed byte per block pair in traversal order, so attention reads each
mask row contiguously. This removes a permuting copy and reduces mask traffic fourfold relative
to the 32-bit interface, with bitwise-identical outputs. The SM90 kernel of Sol-Attn~\cite{sol}
computes the fused exact-plus-summary softmax using a byte lookup in place of its threshold
comparison.

On Wan2.1, the unconditional guidance pass reuses the conditional mask from the same step and
layer. Each branch computes attention with its own keys and values, and the pair requires only
one routing pass.

\section{Experiments}\label{sec:exp}

\subsection{Experimental setup}\label{sec:setup}

\paragraph{Models and prompts.}
We evaluate Wan2.1-14B~\cite{wan} at 720p and 81 frames, HunyuanVideo-13B~\cite{hunyuan} at 720p and 129 frames,
and LTX-2.3-22B~\cite{ltx} at 1088p and 361 frames. These workloads use 75.6K, 118.8K and 93.8K tokens per attention
call, respectively. Wan uses two passes per step for classifier-free guidance. HunyuanVideo uses embedded
guidance and processes video and text tokens together in one pass per step. Each model is evaluated on 16 held-out VidProM prompts~\cite{vidprom} with two seeds per
prompt, for 32 clips per method.

\paragraph{Baselines and budget.}
FlashAttention-3 (FA3)~\cite{fa3} provides the dense reference. Sparse baselines are
SVG2~\cite{svg2}, PISA~\cite{pisa} and Sol-Attn~\cite{sol}. For each clip, we use the fraction of block pairs that
Sol-Attn would compute exactly at the final dense warm-up step as the reference budget. Reference sparsity is one
minus that fraction. The main comparison targets approximately 85\,\% sparsity. Astra-Attn, PISA and Sol-Attn share
the token order within each model. SVG2 targets comparable sparsity with its own clustering. We use its official
pipeline on Wan2.1 and HunyuanVideo and an adaptation on LTX-2.3. The official pipeline has a separate dense
reference, marked in Table~\ref{tab:main}; SVG2's speed-up there is that of our port.

\paragraph{Inference settings.}
Experiments run on NVIDIA SM90 GPUs. Astra-Attn uses the Sol-Attn SM90 kernel with $64\times64$ blocks. On Wan2.1
and HunyuanVideo, the first layer and the first 20\,\% of denoising steps remain dense. On LTX-2.3, stage~1
is dense and sparse attention starts after one dense forward in stage~2, unlike Sol-Attn's setup, which is sparse from the first forward. Astra-Attn fits its allocation at the last
dense step using 32 query blocks. All models use $\lambda=2$ and $\varepsilon=10^{-3}$. For the budgets used
here, Eq.~\eqref{eq:grid} gives grids up to $\beta=3$ on Wan2.1 and HunyuanVideo and up to 2.5 on LTX-2.3.

\paragraph{Metrics and evaluation protocol.}
PSNR, SSIM and LPIPS~\cite{lpips} measure fidelity to the dense clip at the same prompt and seed. VBench~\cite{vbench} provides complementary quality
and consistency scores. In Table~\ref{tab:main}, SC, BC, TF, MS, AQ, IQ, DD and OC denote subject consistency,
background consistency, temporal flickering, motion smoothness, aesthetic quality, imaging quality, dynamic degree
and overall consistency. AVG is their unweighted mean. Speed-ups use the end-to-end dense FA3 run as reference.
Grey values are for LTX-2.3 stage~2 alone, and $^{\dagger}$ marks higher-sparsity Astra-Attn runs.
For SVG2 ($^{*}$), the speed-up is that of our port at the same budget.

\subsection{Video fidelity and latency}\label{sec:main}

\begin{table*}[t]
\caption{Video quality, fidelity and speed-up at matched sparsity. Speed-up is relative to Dense (FA3);
grey values report LTX-2.3 stage~2 only. $^{*}$Official SVG2 pipeline: fidelity against its own dense run.}
\label{tab:main}
\centering
\setlength{\tabcolsep}{3pt}
\resizebox{\linewidth}{!}{%
\begin{tabular}{l ccccccccc ccc cc}
\toprule
\multirow{2}{*}{\textbf{Method}} & \multicolumn{9}{c}{\textbf{VBench}$\uparrow$} & \multicolumn{3}{c}{\textbf{Similarity}} & \multicolumn{2}{c}{\textbf{Efficiency}} \\
\cmidrule(lr){2-10}\cmidrule(lr){11-13}\cmidrule(lr){14-15}
 & \textbf{SC} & \textbf{BC} & \textbf{TF} & \textbf{MS} & \textbf{AQ} & \textbf{IQ} & \textbf{DD} & \textbf{OC} & \textbf{AVG} & \textbf{PSNR}$\uparrow$ & \textbf{SSIM}$\uparrow$ & \textbf{LPIPS}$\downarrow$ & \textbf{Sparsity} & \textbf{Speedup}$\uparrow$ \\
\midrule
\multicolumn{15}{c}{\textbf{\textit{Wan 2.1}} \textit{(14B, Text-to-Video, 720p, 81 Frames)}} \\
\midrule
Dense          & 95.17 & 95.65 & 98.24 & 98.92 & 58.59 & 65.70 & 34.38 & 24.19 & 71.36 & -- & -- & -- & -- & 1.00$\times$ \\
SVG2$^{*}$ & 95.14 & 95.46 & 98.28 & 98.91 & 58.48 & 64.22 & 31.25 & 24.34 & 70.76 & 22.02 & 0.759 & 0.190 & 85.7\% & 1.38$\times$ \\
PISA & 94.94 & 95.76 & 98.23 & 98.95 & 59.44 & 66.25 & 34.38 & 24.28 & 71.53 & 22.50 & 0.783 & 0.167 & 86.0\% & 1.47$\times$ \\
Sol-Attn & 94.99 & 95.62 & 98.37 & 99.00 & 59.42 & 66.40 & 34.38 & 24.14 & 71.54 & 22.78 & 0.783 & 0.162 & 86.0\% & 1.59$\times$ \\
\rowcolor{astrarow}
Astra-Attn & 94.99 & 95.50 & 98.28 & 98.93 & 59.37 & 65.94 & 34.38 & 24.29 & 71.46 & 23.08 & 0.794 & 0.145 & 86.0\% & 1.56$\times$ \\
\rowcolor{astrarow}
Astra-Attn$^{\dagger}$ & 94.98 & 95.62 & 98.28 & 98.92 & 59.36 & 65.98 & 31.25 & 24.28 & 71.08 & 22.72 & 0.780 & 0.159 & 88.9\% & 1.60$\times$ \\
\midrule
\multicolumn{15}{c}{\textbf{\textit{HunyuanVideo}} \textit{(13B, Text-to-Video, 720p, 129 Frames)}} \\
\midrule
Dense          & 96.14 & 95.75 & 99.02 & 99.48 & 57.00 & 65.43 & 53.12 & 20.96 & 73.36 & -- & -- & -- & -- & 1.00$\times$ \\
SVG2$^{*}$ & 94.92 & 95.22 & 98.71 & 99.38 & 55.43 & 65.38 & 50.00 & 23.26 & 72.79 & 24.11 & 0.815 & 0.158 & 84.6\% & 1.49$\times$ \\
PISA & 96.06 & 95.81 & 98.95 & 99.47 & 56.50 & 66.15 & 53.12 & 21.37 & 73.43 & 27.39 & 0.887 & 0.108 & 86.2\% & 1.61$\times$ \\
Sol-Attn & 95.96 & 95.75 & 98.95 & 99.47 & 56.77 & 65.35 & 50.00 & 21.59 & 72.98 & 26.82 & 0.872 & 0.113 & 86.2\% & 1.80$\times$ \\
\rowcolor{astrarow}
Astra-Attn & 96.11 & 95.98 & 98.97 & 99.47 & 56.97 & 64.90 & 50.00 & 21.22 & 72.95 & 27.66 & 0.885 & 0.077 & 86.2\% & 1.75$\times$ \\
\rowcolor{astrarow}
Astra-Attn$^{\dagger}$ & 96.02 & 95.96 & 98.97 & 99.46 & 56.97 & 64.74 & 50.00 & 21.37 & 72.94 & 27.26 & 0.878 & 0.085 & 89.2\% & 1.84$\times$ \\
\midrule
\multicolumn{15}{c}{\textbf{\textit{LTX 2.3}} \textit{(22B, Text-to-Video, 1088p, 361 Frames)}} \\
\midrule
Dense          & 93.06 & 95.42 & 98.28 & 99.35 & 58.06 & 73.26 & 34.38 & 20.07 & 71.49 & -- & -- & -- & -- & 1.00$\times$ \\
SVG2 & 92.51 & 95.22 & 98.23 & 99.34 & 56.98 & 71.91 & 31.25 & 20.01 & 70.68 & 24.33 & 0.829 & 0.146 & 84.8\% & 1.08$\times$ {\color{gray}(1.33$\times$)} \\
PISA & 93.09 & 95.43 & 98.33 & 99.36 & 58.08 & 73.33 & 34.38 & 20.15 & 71.52 & 30.65 & 0.927 & 0.054 & 84.9\% & 1.13$\times$ {\color{gray}(1.49$\times$)} \\
Sol-Attn & 93.09 & 95.32 & 98.34 & 99.36 & 57.96 & 73.10 & 34.38 & 20.20 & 71.47 & 29.63 & 0.915 & 0.061 & 84.9\% & 1.14$\times$ {\color{gray}(1.57$\times$)} \\
\rowcolor{astrarow}
Astra-Attn & 93.11 & 95.41 & 98.25 & 99.35 & 58.07 & 73.40 & 34.38 & 20.15 & 71.52 & 32.10 & 0.941 & 0.041 & 85.0\% & 1.12$\times$ {\color{gray}(1.48$\times$)} \\
\rowcolor{astrarow}
Astra-Attn$^{\dagger}$ & 93.10 & 95.31 & 98.26 & 99.35 & 58.05 & 73.34 & 34.38 & 20.17 & 71.50 & 31.04 & 0.932 & 0.048 & 89.5\% & 1.15$\times$ {\color{gray}(1.58$\times$)} \\
\bottomrule
\end{tabular}}
\end{table*}

\paragraph{Fidelity at matched reference sparsity.}
Improving the assignment of exact blocks increases agreement with the dense reference across all three models
(Table~\ref{tab:main}). The gain over Sol-Attn is smallest on Wan2.1 and largest on LTX-2.3, where Astra-Attn improves
PSNR by 2.48\,dB. Astra-Attn also lowers LPIPS on all three. The paired analysis shows that the PSNR gains are not
confined to a few clips. Relative to PISA, the clearest gain is on LTX-2.3.
On HunyuanVideo, the PSNR difference against PISA is small and PISA has slightly higher SSIM.
VBench offers little separation among methods. We interpret the improvements as
fidelity to dense generation.

\begin{figure}[t]
\centering
\includegraphics[width=\linewidth]{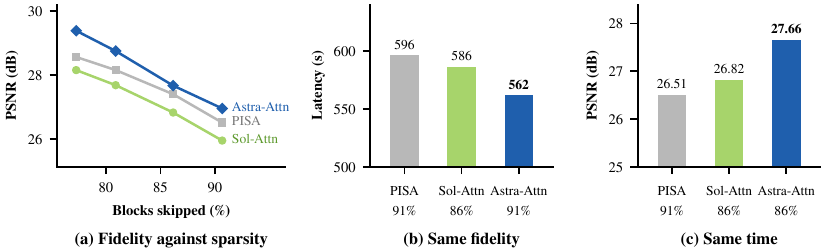}
\caption{HunyuanVideo-13B fidelity and latency per video at reference sparsities of 77\,\%, 81\,\%, 86\,\% and 91\,\%.
PSNR is averaged over 32 videos. (a)~Fidelity across sparsities. (b)~Latency at
similar fidelity. (c)~Fidelity at similar latency. Panels (b) and (c) label the reference sparsities and
use truncated axes.}

\label{fig:frontier}
\end{figure}

\paragraph{Fidelity at lower latency.}
At the matched reference budget, fitting and routing add about 2--3\,\% to Sol-Attn's end-to-end time.
HunyuanVideo shows how the fidelity gain can offset this cost. In Figure~\ref{fig:frontier}, Astra-Attn near 91\,\%
sparsity takes about 4\,\% less time per video than Sol-Attn near 86\,\% (562 against 586\,s), with a paired PSNR
difference of $+0.13$\,dB, and is 0.44\,dB closer to dense than PISA at the
same sparsity. Against the Sol-Attn and PISA operating points with similar latency, Astra-Attn near 86\,\% is 0.84 and
1.15\,dB closer to dense.

This trade-off depends on the model. On LTX-2.3, where stage~2 starts with one dense forward for every method,
Astra-Attn near 90\,\% runs stage~2 about 9\,\% faster than Sol-Attn near 77\,\% at a paired PSNR difference of
$+0.03$\,dB. On Wan2.1, pushing the target to 90\,\% saves 17\,s but loses 0.50\,dB.
The small matched-budget gain on Wan2.1 leaves less room to increase sparsity.

\subsection{Attention efficiency}\label{sec:efficiency}

\begin{figure}[t]
\centering
\includegraphics[width=\linewidth]{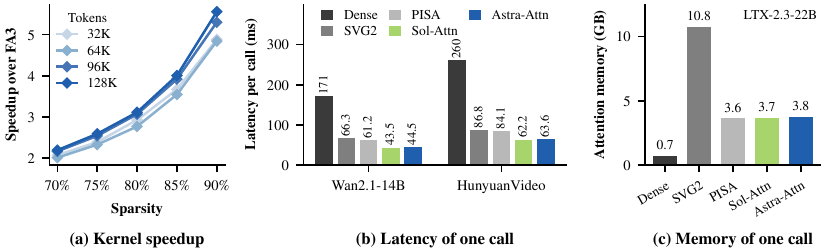}
\caption{Kernel efficiency profiled on an NVIDIA SM90 GPU.  (a)~Speedup of one Astra-Attn call over FA3 across sparsity
and sequence length.  (b)~Latency of one attention call on real activations at the budget of Table~\ref{tab:main},
each model in its token order; SVG2 with warm centroids.  (c)~Peak memory that one video self-attention call adds on
LTX-2.3 (stage~2, 94K tokens).}
\label{fig:kernel}
\end{figure}

\paragraph{Scaling with sparsity and sequence length.}
On synthetic inputs with 40 heads of dimension 128, Astra-Attn's speed-up over FA3 increases as fewer blocks are
computed exactly (Figure~\ref{fig:kernel}a). At 90\,\% sparsity, a complete Astra-Attn call is 4.8--5.6$\times$
faster than FA3 across 32K to 128K tokens. At the shortest and sparsest point, routing accounts for 16\,\%
of Astra-Attn's call time, illustrating that routing overhead becomes more visible as exact attention gets cheaper.

\paragraph{Sources of latency and memory overhead.}
The real-activation results separate work paid once per request from work paid at each attention call
(Figure~\ref{fig:kernel}b,c). At the main budget, routing adds 1.1\,ms to a 43.5\,ms Wan2.1-14B call and
1.4\,ms to a 62.2\,ms HunyuanVideo call. Measuring the head curves, including copies of the
queries, keys, values and dense reference, takes 8.2\,s per request on Wan2.1-14B, 7.8\,s on
HunyuanVideo and 4.7\,s on LTX-2.3. This upfront cost contributes substantially to the end-to-end
gap, especially on LTX-2.3, where sparse attention runs only in stage~2.

On LTX-2.3 model activations, Astra-Attn's sparse call uses similar incremental peak memory to PISA and
Sol-Attn. The warm-up measurement transiently adds 5.4\,GB on LTX-2.3, compared with 3.8\,GB for a sparse call.

\subsection{Ablations of allocation and routing}\label{sec:ablation}

\begin{figure}[t]
\centering
\includegraphics[width=\linewidth]{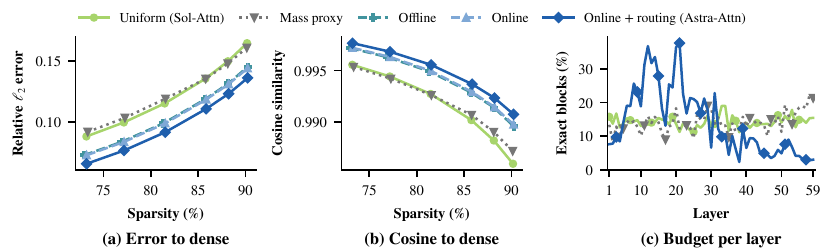}
\caption{Attention-level ablation on HunyuanVideo-13B at equal exact-block budget.  (a,\,b)~Error against
dense attention (mean over layers, three steps and four development requests).  (c)~Exact blocks per layer at
86\,\% skipped; routing leaves the online budget unchanged, and the offline table gives nearly the same one (not drawn).}
\label{fig:ablation}
\end{figure}

We compare policies on the same attention calls from four HunyuanVideo development prompts
(Figure~\ref{fig:ablation}). The shared-threshold baseline uses one $\beta$. The mass proxy replaces measured error with pooled probability mass assigned to summaries, averaged across query rows.
It computes the probabilities by applying a softmax to $s_{ij}+\log n_j$ over key blocks.
The offline table is fitted on eight separate calibration prompts. Online allocation fits the table on the current
request, and the full Astra-Attn policy adds query-aware routing.

\paragraph{Why measure error?}
Omitted attention mass is a useful proxy when unselected blocks are dropped. With a summary, mass can also
come from a block that the approximation represents well. In our ablation, allocating by the mass proxy stays
close to the shared threshold, whereas allocating by measured error moves exact blocks towards layers in
which the shared threshold incurs larger errors. Some layers become less accurate as a result. The gain comes
from reducing total error across layers.

\paragraph{What does fitting each request add?}
The HunyuanVideo cross-prompt analysis shows a penalty for transferring a table fitted to a single different prompt
(Figure~\ref{fig:observe}c). The HunyuanVideo table fitted on eight prompts is within 1\,\% of online allocation
in error across the tested budgets. Together, the two analyses show that the benefit depends on the strength of
the offline fit. Online allocation recovers the accuracy of the calibrated table in the HunyuanVideo ablation
without a separate calibration run.

\paragraph{Does routing help at the same count?}
Keeping the online allocation fixed, query-aware routing reduces relative $\ell_2$ error by 6--10\,\%.
Figure~\ref{fig:ablation}c shows that the per-layer block counts are unchanged in this comparison. The allocation
provides most of the reduction over the shared threshold, and ranking the blocks adds a consistent gain.

\paragraph{Sharing the guidance mask.}
In a separate Wan2.1-1.3B diagnostic, sharing the conditional mask with the unconditional pass
reduced guided attention error by 3\,\%. The change in video PSNR was $+0.10$\,dB,
indicating a negligible effect on video fidelity.

\section{Related work}

\paragraph{Sparse attention for video diffusion.}
Static patterns exploit locality in space and time~\cite{sta,radial}; trainable sparse attention fine-tunes the
model~\cite{vsa,sla}.  Among training-free dynamic methods, Sparse VideoGen~\cite{svg1} classifies heads as
spatial or temporal, SpargeAttention~\cite{sparge} and XAttention~\cite{xattn} select blocks by a proxy score, and
SVG2~\cite{svg2} clusters tokens by semantic similarity. SVG-EAR~\cite{svgear} uses both cluster-based
compensation and an error probe to route blocks. PISA~\cite{pisa} and Sol-Attn~\cite{sol} also approximate
unselected blocks. Astra-Attn combines per-request budget allocation with a closed-form, query-dependent score
on fixed-size blocks. The evaluated implementation uses Sol-Attn's correction and fused attention pass.

\paragraph{Budget allocation across heads.}
Fixed top-$k$ and cumulative-mass top-$p$ budgets~\cite{minference,twilight}, margins to a running
maximum~\cite{vecattn} and Sol-Attn's standardised threshold~\cite{sol} use one global setting for every head.
Several methods do treat heads differently, with settings fixed before inference: Sparse VideoGen~\cite{svg1}
assigns each head a pattern type, Sparse-vDiT~\cite{sparsevdit} and DiTFastAttnV2~\cite{ditfastattn2} choose a
pattern per head from calibration prompts, and MoA~\cite{moa} profiles a window rule per head of a language model.
Astra-Attn instead fits a budget per head on the request being generated, from the error measured at a step that is
already dense, without a separate calibration run for the head table.  Within a head, most methods rank blocks by attention mass
alone~\cite{svg2,xattn,sol}, and PISA adds a prior on the block's key covariance that is the same for every
query~\cite{pisa}; Astra-Attn's routing projects the key spread on the query at hand.

\paragraph{Orthogonal acceleration.}
Step caching~\cite{teacache,taylorseer} and faster exact kernels~\cite{fa,fa3} compose with sparse attention and
are not studied here.

\section{Conclusion}

Astra-Attn uses measurements from the final dense warm-up step to allocate exact blocks across attention
heads and uses a query-dependent score to select the blocks within each head. At matched warm-up
reference budgets, it improves fidelity to dense outputs across three video diffusion transformers.
On LTX-2.3 and HunyuanVideo, the additional fidelity also permits a sparser configuration with lower
measured latency and similar or higher PSNR.

\end{document}